\documentclass[pdflatex,sn-mathphys-num]{sn-jnl}

\usepackage{graphicx}%

\usepackage{amsmath,amssymb,amsfonts}%

\usepackage[title]{appendix}%
\usepackage{xcolor}%
\usepackage{textcomp}%

\usepackage{booktabs}%

\usepackage{mdframed}
\usepackage{rotating}
\makeatletter
\@ifundefined{Gread@transgrouptrue}{}{\let\Gread@transgrouptrue\Gread@transgroupfalse}
\makeatother
\hypersetup{pdftitle={Extraction of Adverse Drug Events Using Knowledge-enhanced Transformer-based Models},pdfauthor={Yu Geng, Li Liu, William K. Cheung}}

\begin{document}

\title[Adverse Drug Event Extraction]{Extraction of Adverse Drug Events Using Knowledge-enhanced Transformer-based Models}

\author*[1]{\fnm{Yu} \sur{Geng}}\email{yugeng@comp.hkbu.edu.hk}
\author[2]{\fnm{Li} \sur{Liu}}\email{liliu@cqupt.edu.cn}
\author[1]{\fnm{William K.} \sur{Cheung}}\email{william@comp.hkbu.edu.hk}

\affil[1]{\orgdiv{Department of Computer Science}, \orgname{Hong Kong Baptist University}, \orgaddress{\city{Hong Kong SAR}, \country{China}}}
\affil[2]{\orgdiv{Key Laboratory of Big Data Intelligent Computing}, \orgname{Chongqing University of Posts and Telecommunications}, \orgaddress{\city{Chongqing}, \country{China}}}

\abstract{
Adverse drug events (ADEs) pose a significant challenge to patient safety and call for advanced methods to identify and extract them from clinical notes. We investigate two innovative approaches to improving ADE extraction. The first uses biomedical knowledge graphs to guide model training through embedding space mapping. The second uses GPT to augment the training data and thereby distill knowledge from a large language model (LLM). Extensive experiments on the 2018 n2c2 dataset demonstrate that both approaches improve ADE detection while maintaining or improving model efficiency. Our findings suggest that integrating external knowledge and using LLMs for data augmentation can significantly improve both the accuracy and the memory efficiency of ADE extraction.
}

\keywords{Adverse Drug Event Extraction, Knowledge Graph, Large Language Model, Knowledge Distillation}

\maketitle

\section{Introduction}\label{sec1}
Preventing adverse events that may result from medication use is essential to patient safety. The US Food and Drug Administration's Adverse Event Reporting System (FAERS) is a pharmacovigilance database designed to serve as an authoritative resource for physicians~\cite{ahmad2003adverse}. Maintaining the database, however, requires regular manual data entry. Electronic health records (EHRs) provide a systematic means of storing health information about individual patients and populations~\cite{gunter2005emergence}. Clinical notes in EHRs summarize interactions between patients and healthcare providers~\cite{rosenbloom2010generating}. They document clinical observations and impressions, treatments, prescribed medications and adverse drug events (ADEs), among other information. ADEs encompass harmful effects associated with medication use, including adverse drug reactions (ADRs) and overdoses. Detecting and monitoring ADEs is therefore critical to pharmaceutical development, as these activities help improve patient safety and reduce the severity of ADEs.

Natural language processing (NLP) can support large-scale pharmacovigilance by automating the extraction of medication-related entities~\cite{liu2019towards}. NLP techniques convert information in clinical narratives into structured representations that computers can process. These narratives describe the strength, dosage, duration and frequency of medication use, the dosage form and route of administration, the reason for treatment and any observed ADEs. Extracting this information involves identifying mentions of these concepts and linking them to the corresponding medications. Accurate extraction and organization of ADE-related information from clinical notes can inform clinical care and guide adjustments to treatment.

Traditional approaches to ADE extraction rely on rules or on machine learning with conditional random fields (CRFs) and handcrafted features. The 2018 n2c2 shared task on adverse drug events and medication extraction in EHRs (n2c2)~\cite{henry20202018} and the Medications and Adverse Drug Events from Electronic Health Records challenge (MADE 1.0)~\cite{jagannatha2019overview} both provided datasets for medication entity extraction in clinical NLP. Most participants used a neural architecture combining a bidirectional long short-term memory network with a CRF (BiLSTM--CRF). In this study, we use the n2c2 dataset for training and evaluation. ADEs occur relatively infrequently in this corpus. Both Reasons and ADEs can refer to signs or symptoms, making the two labels easy to confuse. Distinguishing them is essential for accurate relation extraction. When writing clinical notes, physicians draw on their medical knowledge as they record their observations. We therefore consider external knowledge important for a model to distinguish cause from effect. We incorporate biomedical knowledge into BERT by aligning the representations at an intermediate layer with knowledge embeddings learned from an external database. This alignment allows domain knowledge to guide the model. Our second approach uses a Generative Pre-trained Transformer (GPT), a large language model (LLM), as a teacher for data augmentation. We create additional training examples and incorporate them into the training set to improve the model's ability to identify and extract ADEs from clinical notes. We also investigate whether reducing the number of BERT layers can improve memory efficiency.

\section{Related Work}\label{sec2}

\subsection{The 2018 n2c2 Shared Task Track 2}

\begin{table}[htb]\tiny
\setlength{\tabcolsep}{1.4pt}
\caption{Dataset statistics for Track 2 of the 2018 n2c2 shared task}
        \begin{tabular}{|l|llll|}
        \hline
            Task & Type & Training  & Test & Description \\ \hline
            ~ & Drug & 16225 & 10575 & The name of a medication \\ 
            ~ & Strength & 6691 & 4230 & The concentration level of a medication \\ 
            ~ & Dosage & 4221 & 2681 & A specific quantity of medication to be taken \\ 
            Entity & Duration & 592 & 378 & The length of time a medication should be taken \\ 
            Extraction & Frequency & 6281 & 4012 & How often a medication should be administered \\ 
            ~ & Form & 6651 & 4359 & The physical form of the medication \\ 
            ~ & Route & 5476 & 3513 & The method by which a medication is delivered to the body \\ 
            ~ & Reason & 3855 & 2545 & Indications for medication use, including conditions, symptoms, or diseases \\ 
            ~ & ADE & 959 & 625 & Negative reactions potentially caused by the medication \\ \hline
            ~ & Drug-Strength & 6702 & 4244 & Associates a medication's name with its concentration level \\ 
            ~ & Drug-Dosage & 4225 & 2695 & Links a medication's name with a specific dosage to be taken \\ 
            ~ & Drug-Duration & 643 & 426 & Establishes a connection between a medication's duration and its name \\ 
            Relation & Drug-Frequency & 6310 & 4034 & Associates a medication's name with how often it should be taken \\ 
            Identification & Drug-Form & 6654 & 4374 & Links a medication's form with its name \\ 
            ~ & Drug-Route & 5538 & 3546 & Connects a medication's administration route with its name \\ 
            ~ & Drug-Reason & 5169 & 3410 & Associates a medication's name with the reasons for its prescription \\ 
            ~ & Drug-ADE & 1107 & 733 & Links an adverse drug event (ADE) with the name of the medication \\ \hline
        \end{tabular}
    \label{n2c2 data}
\end{table}

\begin{figure*}[htb]
  \centering
  \includegraphics[width=5in]{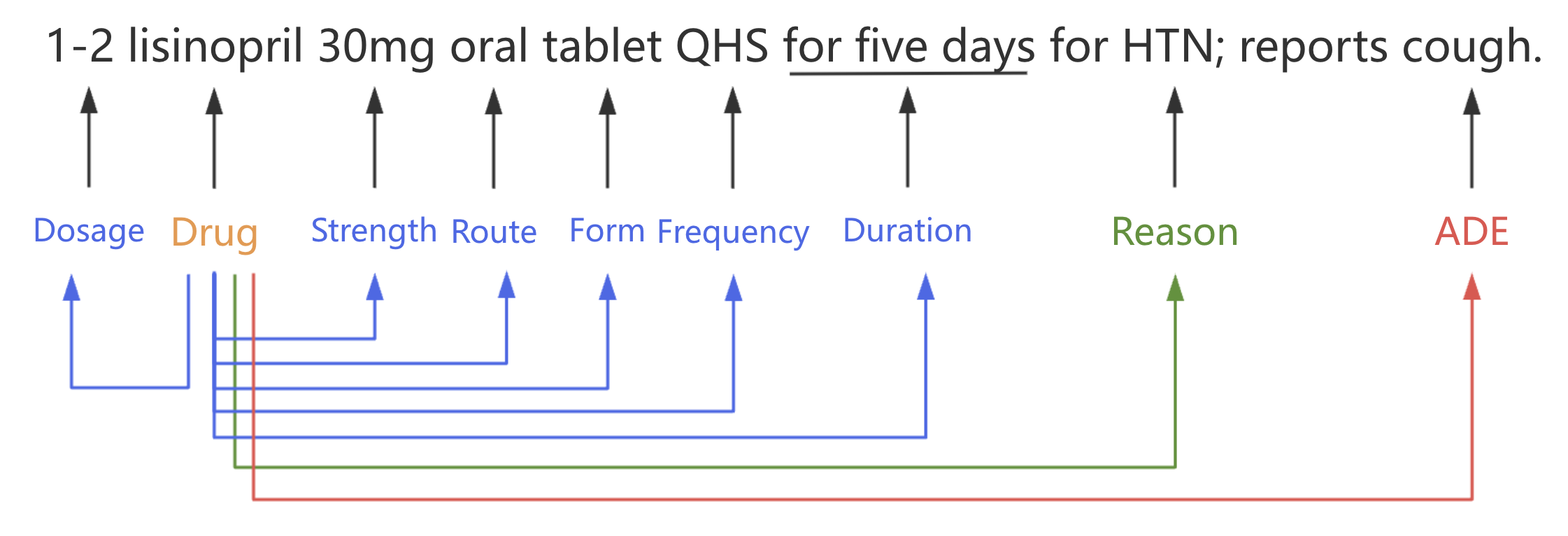}
\caption{Example of annotations in Track 2 of the 2018 n2c2 shared task}
  \label{n2c2 illust}
\end{figure*}

Our study addresses the problem defined in Track 2 of the 2018 n2c2 shared task~\cite{henry20202018}. This track comprises three language processing tasks related to ADEs. (i) \textit{Entity Extraction} identifies drugs, their attributes and ADEs. (ii) \textit{Relation Identification} takes gold-standard concepts as input and identifies the relations linking them to drugs. (iii) \textit{End-to-End} systems process raw clinical narratives to detect the concepts and link them to the corresponding drugs.

Shared tasks allow researchers to compare algorithms on the same task using the same dataset. Their use has grown across a range of research problems in recent years. Available datasets include clinical notes, death reports, drug labels, social media posts, biomedical literature and synthetic patient data. The n2c2 challenge builds on earlier ADE and medication extraction tasks and covers a broader range of concepts and relations. Table~\ref{n2c2 data} summarizes the n2c2 data, and Figure~\ref{n2c2 illust} illustrates the annotations~\cite{dandala2020extraction}.
%
%

\subsection{Joint Modeling of Entities and Relations}

Conventional systems divide entity and relation extraction into two subtasks, named entity recognition (NER) and relation classification. This pipeline inevitably propagates errors from entity recognition to relation classification. Three features of the task contribute to this problem. (i) When entity annotations overlap, sequence-labeling approaches to NER can lose information. Consider the sentence ``she was on furosemide and became hypotensive requiring norepinephrine,'' in which hypotension is an ADE associated with furosemide and also the Reason for administering norepinephrine. (ii) A conventional context window may provide too little information to determine whether a mention should receive the ADE label, the Reason label or neither. In ``Patient reports nausea. Started on ondansetron,'' identifying nausea as the Reason for treatment requires information from both sentences. (iii) The corpus annotates a sign or symptom as an ADE or Reason only when it is linked to a drug. Consequently, some signs and symptoms remain unannotated. The corpus alone therefore provides insufficient training data for relation classification because it does not capture negative drug--ADE and drug--Reason pairs.

Several methods jointly learn NER and relation classification. Dandala \textit{et al.}~\cite{dandala2020extraction} proposed a deep learning approach that simultaneously extracts drug-related concepts and the relations between them. For each drug, the model constructs a distinct representation of the sentence to identify the associated concepts and relations together. It learns context-dependent word meanings from MIMIC-III~\cite{johnson2016mimic} and uses graph embeddings derived from FAERS~\cite{edwards2013bisphosphonates} to improve relation extraction, particularly when the surrounding text provides insufficient evidence. The multi-task transfer learning method for ADE extraction (MTTLADE)~\cite{el2021mttlade} combines transformer-based language models with multi-task learning. Its dual-task sequence-labeling scheme addresses complex cases, including the multi-head problem and disjoint ADE pairs. MTTLADE exploits the connections between the two tasks to improve learning and uses pretrained language models to strengthen task representations. By sharing representations across tasks, the model reduces the number of parameters, improves generalization and helps prevent overfitting. It outperforms single-task models and can learn multiple related tasks simultaneously, even with limited training data.

\subsection{Other Works}

Several approaches to the 2018 n2c2 Adverse Drug Events and Medication Extraction task perform NER and relation classification separately. Wei \textit{et al.}~\cite{wei2020study} combined three models in a collaborative framework for entity extraction, namely a BiLSTM--CRF, a CRF and a joint learning model. For relation identification, they combined convolutional and recurrent neural networks in parallel and then applied postprocessing. Yang \textit{et al.}~\cite{yang2020identifying} evaluated LSTM--CRFs and an RCNN for entity extraction. They used gradient boosting with contextual and semantic features to identify relations. Christopoulou \textit{et al.}~\cite{christopoulou2020adverse} used a BiLSTM--CRF for entity extraction and an ensemble with majority voting for relation identification. For relations within sentences, they developed two separate models, a weighted BiLSTM and a walk-based model. For relations across sentences, they used a transformer network. Kim and Meystre~\cite{kim2020ensemble} stacked four classifiers for entity extraction (CRF, CRFext, SEARN and BiLSTM) and then used a support vector machine (SVM) to identify relations. The GNTeam system~\cite{belousov2019gnteam} used a BiLSTM--CRF for entity extraction and a position-aware LSTM for relation identification.

\subsection{Knowledge Enhanced Pre-trained Models and LLM Distillation}

Pretrained models learn informative representations from large training corpora, but they can lack robustness and interpretability. Incorporating knowledge into pretrained models can improve their ability to understand text and reason logically, while also making their predictions more interpretable. We distinguish three approaches to knowledge enhancement. (i) \textit{Feature fusion.} A knowledge base can supply information such as sentiment polarity, supersenses and entity spans. A feature-fusion knowledge-enhanced pretrained model (KEPTM) incorporates this information through a trainable embedding matrix whose parameters are learned during pretraining~\cite{ke2020sentilare, sun2019ernie, sun2020ernie}. (ii) \textit{Combining embeddings.} These methods use representation learning to bridge symbolic knowledge and deep neural networks. The choice of learning algorithm can strongly affect performance. Models align tokens with entities and combine their embeddings through attention or other weighting mechanisms~\cite{zhang2019ernie, peters2019knowledge}. Different algorithms for different types of knowledge, however, produce heterogeneous semantic spaces. Some models address this problem by learning node embeddings together with their contexts~\cite{lv2020graph, wang2021kepler}. (iii) \textit{Unifying data structures.} Structural differences between knowledge graphs (KGs) and the original training data have led some approaches to use separate representation learning algorithms for the two sources. Although this incorporates more information, combining the resulting heterogeneous semantic spaces is difficult. To facilitate integration, models convert relational triples from KGs into sequences so that a single encoder can learn representations of both graphs and text~\cite{liu2020k, sun2020colake, he2019integrating}. More recently, Liu et al.~\cite{liu2024knowledge} proposed selecting relevant paths in a knowledge graph to provide context for LLMs, improving performance on knowledge-intensive tasks. Jiang et al.~\cite{jiang2024efficient} used lightweight adapters to align KG embeddings with embeddings generated by LLMs, improving factual consistency.

Despite substantial advances, large language models such as GPT-4 often operate as black boxes and require extensive computational resources. These limitations have motivated efforts to distill their capabilities into smaller, more memory-efficient models. Knowledge distillation~\cite{hinton2015distilling} transfers knowledge from a teacher model to a smaller student model. Some studies~\cite{alpaca,peng2023instruction} focus on transferring general LLM capabilities so that the student can perform at a level comparable to its teacher. For example, EvoKD~\cite{liu2024evolving} uses active learning to improve data generation, enhancing the performance of smaller models on text classification and generation tasks. Other work focuses on transferring task-specific skills. Farina \textit{et al.}~\cite{farina2023distillation} developed a hallucination-free framework for sequence tagging that achieved state-of-the-art results on multiple datasets and is suitable for distilling large models in few-shot settings. Together, these studies show that distillation from LLM teachers can improve specific student capabilities while making the resulting models more efficient and accessible.

\subsection{Motivation}
Preventing ADEs is essential to patient safety. Detecting ADEs in clinical notes is also important for pharmaceutical development because it helps reduce the severity of medication-related harm. We therefore study ADE extraction, a key problem in healthcare analytics, using the training and test sets from Track 2 of the 2018 n2c2 shared task on ADEs~\cite{henry20202018}.

We propose two approaches to improving ADE extraction. One draws on external medical knowledge, and the other uses LLM knowledge distillation. Three observations motivate these approaches. (i) ADEs occur relatively infrequently in the n2c2 dataset. (ii) Both Reasons and ADEs describe signs or symptoms, making the labels easy to confuse. (iii) Clinicians can readily resolve ambiguous terms by considering the context of a note and drawing on their medical knowledge.

In our experiments with LLM knowledge distillation, we also investigate how to reduce model size, a key step toward improving memory efficiency.

\section{Knowledge-Guided ADE Extraction}

We first use Bidirectional Encoder Representations from Transformers (BERT) to extract ADEs, Reasons and other drug-related attributes from clinical notes. We then introduce external medical knowledge to guide the training of the extraction model. Through embedding space mapping, we project BERT representations into the corresponding knowledge graph embedding spaces and align the two sets of representations.

\subsection{Methodology}

We use Adverse Event Open Learning through Universal Standardization (AEOLUS)~\cite{banda2016curated} as our external knowledge source. It contains drug--ADE and drug--Reason pairs. Learning word embeddings from both the local sentence context and a knowledge graph can introduce competing objectives, potentially limiting the overall benefit of alignment. The key to our approach is to align biomedical knowledge embeddings with the representations at an intermediate layer of BERT. This allows external domain knowledge to guide BERT during training while leaving the subsequent layers free to model the local context and further disambiguate the entities.

\subsubsection{Data Labeling Scheme}

We train our ADE extraction models on the drug-centered n2c2 dataset. In n2c2, every entity other than a Drug is linked to one or more drugs. What distinguishes this relation extraction (RE) task is that annotating an attribute requires identifying a corresponding drug relation. We use a relation extraction labeling scheme similar to those of state-of-the-art (SOTA) models~\cite{wei2020study,dandala2020extraction,el2021mttlade}. Given a sentence in which the drug entities have been identified, we generate a separate sequence of attribute labels for each drug in the sentence.

\subsubsection{BERT Structure}
BERT~\cite{devlin2018bert} is a transformer-based model that typically comprises 12 layers and encodes the meaning of an input sequence. We use the GENIA Sentence Splitter~\cite{saetre2007akane} to identify sentence boundaries and WordPiece to tokenize each sentence. For an input sequence of $m$ tokens, $\left\{t_{1}, t_{2}, \ldots, t_{m}\right\}$, BERT produces a 768-dimensional contextual embedding for each token. For each token $t$, we pass its final-layer representation $u$ to a logistic regression classifier with a softmax function. The resulting probability distribution over labels $y$ for token $t$ is given by

\begin{equation}
P(y \mid t)=\operatorname{softmax}\left(W^{T} u+b\right).
\end{equation}

We train the model by minimizing the categorical cross-entropy loss

\begin{equation}
\mathcal{L}_{\text {annotation }}=-\sum_{t=1}^{m} \sum_{j=1}^{N} \hat{y}_{t_{j}} \log (P(y=j \mid t)),
\end{equation}
where $\hat{y}_{t_{j}}$ denotes the ground-truth label, and $N$ is the total number of tags. We assign each token the tag with the highest predicted probability.

\subsubsection{Creating Knowledge Graph Embedding using BiGI}
Before training BERT, we generate entity embeddings from two knowledge databases, Drug-ADE and Drug-Reason. We construct a separate bipartite graph from the pairs in each database.

We apply BiGI~\cite{cao2021bipartite} to each bipartite knowledge graph to learn node embeddings that capture community structure among nodes of the same type and long-range dependencies between nodes of different types. We train BiGI by minimizing binary cross-entropy to maximize the mutual information between global and local representations. The objective uses the Jensen--Shannon divergence between the joint distribution and the product of the marginal distributions. We express this local--global infomax objective as the following noise-contrastive loss.

\begin{equation}
\begin{aligned}
\mathcal{L}_{graph}=&-\frac{1}{|E|+|\widetilde{E}|}\left(\sum_{i=1}^{|E|} \mathbb{E}_{G}\left[\log \mathcal{D}\left(\boldsymbol{g}_{(u, v)}^{h}, \boldsymbol{g}\right)\right]+\right.\\
&\left.\sum_{i=1}^{|\widetilde{E}|} \mathbb{E}_{\widetilde{G}}\left[\log \left(1-\mathcal{D}\left(\widetilde{\boldsymbol{g}}_{(u, v)}^{h}, \boldsymbol{g}\right)\right)\right]\right)
\end{aligned}
\end{equation}

Here, $G$ denotes the original graph and $E$ its edge set. The corrupted graph and its edge set are denoted by $\widetilde{G}$ and $\widetilde{E}$, respectively. The two node sets are $U$ and $V$, where $u \in U$ represents a drug and $v \in V$ represents an ADE or a Reason. The discriminator $\mathcal{D}$ scores the correspondence between local and global representations according to

\begin{equation}
\mathcal{D}\left(\boldsymbol{g}_{(u, v)}^{h}, \boldsymbol{g}\right)=\sigma\left(\left(\boldsymbol{g}_{(u, v)}^{h}\right)^{T} W_{b} \boldsymbol{g}\right),
\end{equation}
where $W_{b}$ is a weight matrix, $\boldsymbol{g}_{(u, v)}^{h}$ denotes the local representation, and $\boldsymbol{g}$ denotes the global representation.

Applying BiGI to the two bipartite graphs separately yields two sets of node embeddings, each in its own knowledge embedding space.

\subsubsection{Aligning Embedding Spaces between BERT and Knowledge}
\begin{figure*}[htb]
  \centering
  \includegraphics[width=\linewidth]{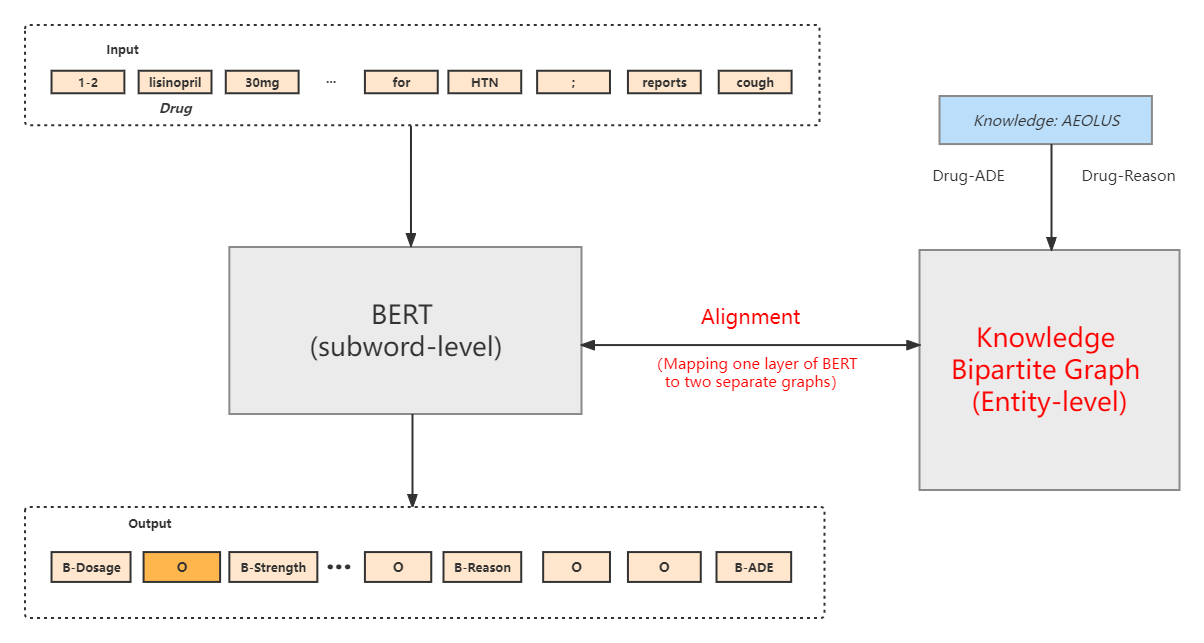}
\caption{Architecture of the knowledge-guided ADE extraction model}
  \label{arch}
\end{figure*}

Each BERT layer produces contextual token embeddings in its own representation space. To guide training with external knowledge, we learn two mapping functions that project embeddings from one selected BERT layer into the drug--ADE and drug--Reason embedding spaces, respectively. After alignment, we continue to pass the selected layer's embeddings to the next BERT layer. We supervise the mappings using ``anchors,'' which link an entity in a BERT input sequence to the same entity in a knowledge graph. The anchors are drugs and ADEs for the drug--ADE graph, and drugs and Reasons for the drug--Reason graph. For each anchor, we map the BERT embedding of the entity's first token to the corresponding entity embedding learned by BiGI. Figure~\ref{arch} shows the overall model architecture.

We use mean squared error loss to minimize the distance between the mapped BERT token embedding and the corresponding BiGI entity embedding. We express the loss for aligning the BERT and knowledge embedding spaces as
\begin{equation}
\mathcal{L}_{alignment}\left(\phi, Z^{B}, Z^{K G}, A n c h\right)=
\sum_{\left(v_{e n t}^{B}, u_{e n t}^{K G}\right) \in A n c h}\left\|\phi\left(z_{t o k_{0}}^{B} ; \Theta\right)
-z_{e n t}^{K G}\right\|_{F},
\end{equation}
where $\|\cdot\|_{F}$ denotes the Frobenius norm used to measure the distance between the mapped BERT embedding and the knowledge embedding. The mapping function $\phi$ can be linear or nonlinear. $Z^{B}$ and $Z^{K G}$ denote the BERT and knowledge embedding spaces, respectively. Each pair $\left(v_{e n t}^{B}, u_{e n t}^{K G}\right) \in A n c h$ links an entity in the BERT sequence to the same entity in the knowledge graph. The vector $z_{t o k_{0}}^{B}$ is the BERT embedding of the entity's first token, and $z_{e n t}^{K G}$ is the corresponding knowledge embedding.

We do not use the mapping functions at test time. We expect training to bring the embedding space of the selected BERT layer into closer alignment with the knowledge embedding spaces.

\subsubsection{Joint Loss Function}

Our objective is to learn the knowledge graph representations and train BERT jointly. The final loss is a weighted sum of the individual losses.

\begin{equation}
\mathcal{L}=\alpha \mathcal{L}_{\text {annotation }}+\beta \mathcal{L}_{\text {graph }}+\gamma \mathcal{L}_{\text {alignment }}
\end{equation}

Here, $\alpha$, $\beta$ and $\gamma$ are hyperparameters that weight the three losses. Both $\mathcal{L}_{\text {graph }}$ and $\mathcal{L}_{\text {alignment }}$ comprise two terms, one for the drug--ADE graph and one for the drug--Reason graph.


\subsection{Experiments}

\subsubsection{N2c2 2018 Dataset}
The n2c2 dataset~\cite{henry20202018} contains 505 discharge summaries from the MIMIC-III clinical database. The training set contains 303 summaries and the test set contains 202. The annotations identify Drug entities and eight associated attributes, namely Strength, Dosage, Duration, Frequency, Form, Route, Reason and ADE.

Each input consists of a drug-related sentence and its target drug. If a sentence mentions multiple drugs, we generate a separate input sequence for each one. For example, consider the sentence ``He was treated for HAP with vancomycin and cefepime.'' We duplicate the sentence to create two inputs, one for vancomycin and one for cefepime.

\subsubsection{Evaluation Metrics}

We evaluate extraction performance using the official scripts from the 2018 n2c2 challenge. We report micro-averaged precision (P), recall (R) and F1 score (F1) for all categories of entities and relations.

The primary n2c2 evaluation uses lenient matching. A predicted entity is correct if its type matches the reference type and its span overlaps the gold-standard span either partially or completely. A predicted relation is correct if both entities and the type of relation between them are correctly identified.

\begin{sidewaystable}[p]\footnotesize
\setlength{\tabcolsep}{5.5pt}
\caption{Extraction performance with knowledge guidance at different BERT layers}
        \begin{tabular}{|l|l|c|c|c|c|c|c|c|c|c|}
        \hline
            The Layer & Performance & Strength & Dosage & Duration & Frequency & Form & Route & Reason & ADE & Overall \\ 
            Guided & Metrics & ~ & ~ & ~ & ~ & ~ & ~ & ~ & ~ & (micro) \\ \hline \hline
            ~ & Precison & 0.9902 & 0.9638 & 0.9044 & 0.9891 & 0.9755 & 0.9699 & 0.9284 & 0.7956 & 0.9755 \\ 
            No Guided & Recall & 0.9766 & 0.9735 & 0.8757 & 0.9464 & 0.9594 & 0.9627 & 0.8868 & 0.8160 & 0.8832 \\ 
            ~ & F1 score & 0.9833 & 0.9686 & 0.8898 & 0.9673 & 0.9674 & 0.9663 & 0.9072 & 0.8057 & 0.9271 \\ \hline \hline
            ~ & Precison & 0.9874 & 0.9666 & 0.8968 & 0.9797 & 0.9670 & 0.9665 & 0.9160 & 0.7974 & 0.9715 \\ 
            L1 & Recall & 0.9780 & 0.9608 & 0.8968 & 0.9506 & 0.9560 & 0.9516 & 0.9002 & 0.7744 & 0.8817 \\ 
            ~ & F1 score & 0.9827 & 0.9637 & 0.8968 & 0.9650 & 0.9615 & 0.9590 & \textbf{0.9080} & 0.7857 & 0.9245 \\ \hline
            ~ & Precison & 0.9873 & 0.9466 & 0.9185 & 0.9883 & 0.9731 & 0.9623 & 0.9422 & 0.6991 & 0.9703 \\ 
            L2 & Recall & 0.9773 & 0.9728 & 0.8651 & 0.9462 & 0.9539 & 0.9582 & 0.8523 & 0.8624 & 0.8801 \\ 
            ~ & F1 score & 0.9823 & 0.9595 & 0.8910 & 0.9668 & 0.9634 & 0.9602 & 0.8950 & 0.7722 & 0.9230 \\ \hline
            ~ & Precison & 0.9838 & 0.9582 & 0.9024 & 0.9842 & 0.9690 & 0.9628 & 0.9127 & 0.7578 & 0.9692 \\ 
            L3 & Recall & 0.9766 & 0.9586 & 0.9048 & 0.9459 & 0.9546 & 0.9567 & 0.8955 & 0.8208 & 0.8818 \\ 
            ~ & F1 score & 0.9802 & 0.9584 & 0.9036 & 0.9647 & 0.9617 & 0.9597 & 0.9040 & 0.7880 & 0.9234 \\ \hline
            ~ & Precison & 0.9904 & 0.9499 & 0.8954 & 0.9924 & 0.9678 & 0.9669 & 0.8992 & 0.8474 & 0.9718 \\ 
            L4 & Recall & 0.9745 & 0.9620 & 0.8836 & 0.9429 & 0.9502 & 0.9556 & 0.9006 & 0.7552 & 0.8796 \\ 
            ~ & F1 score & 0.9824 & 0.9559 & 0.8895 & 0.9670 & 0.9589 & 0.9612 & 0.8999 & 0.7986 & 0.9234 \\ \hline
            ~ & Precison & 0.9838 & 0.9652 & 0.9264 & 0.9762 & 0.9710 & 0.9696 & 0.9016 & 0.8249 & 0.9711 \\ 
            L5 & Recall & 0.9792 & 0.9620 & 0.7989 & 0.9521 & 0.9521 & 0.9547 & 0.9108 & 0.7840 & 0.8819 \\ 
            ~ & F1 score & 0.9815 & 0.9636 & 0.8580 & 0.9640 & 0.9614 & 0.9621 & 0.9062 & 0.8039 & 0.9243 \\ \hline
            ~ & Precison & 0.9747 & 0.9660 & 0.8895 & 0.9826 & 0.9712 & 0.9571 & 0.9304 & 0.8136 & 0.9709 \\ 
            L6 & Recall & 0.9825 & 0.9549 & 0.8942 & 0.9449 & 0.9452 & 0.9599 & 0.8927 & 0.8240 & 0.8809 \\ 
            ~ & F1 score & 0.9786 & 0.9604 & 0.8918 & 0.9634 & 0.9580 & 0.9585 & \textbf{0.9112} & \textbf{0.8188} & 0.9237 \\ \hline
            ~ & Precison & 0.9850 & 0.9642 & 0.8540 & 0.9799 & 0.9750 & 0.9644 & 0.9186 & 0.8288 & 0.9722 \\ 
            L7 & Recall & 0.9801 & 0.9638 & 0.9286 & 0.9474 & 0.9502 & 0.9550 & 0.8963 & 0.7744 & 0.8815 \\ 
            ~ & F1 score & 0.9826 & 0.9640 & 0.8897 & 0.9634 & 0.9625 & 0.9597 & \textbf{0.9073} & 0.8007 & 0.9247 \\ \hline
            ~ & Precison & 0.9792 & 0.9682 & 0.9463 & 0.9834 & 0.9739 & 0.9642 & 0.9130 & 0.8127 & 0.9724 \\ 
            L8 & Recall & 0.9809 & 0.9433 & 0.8862 & 0.9477 & 0.9488 & 0.9510 & 0.8986 & 0.7984 & 0.8795 \\ 
            ~ & F1 score & 0.9800 & 0.9556 & 0.9153 & 0.9652 & 0.9612 & 0.9576 & 0.9057 & 0.8055 & 0.9236 \\ \hline
            ~ & Precison & 0.9834 & 0.9642 & 0.8960 & 0.9860 & 0.9762 & 0.9527 & 0.9499 & 0.7260 & 0.9716 \\ 
            L9 & Recall & 0.9811 & 0.9657 & 0.8889 & 0.9474 & 0.9495 & 0.9624 & 0.8640 & 0.8608 & 0.8812 \\ 
            ~ & F1 score & 0.9822 & 0.9650 & 0.8924 & 0.9663 & 0.9627 & 0.9575 & 0.9049 & 0.7877 & 0.9242 \\ \hline
            ~ & Precison & 0.9908 & 0.9478 & 0.8898 & 0.9911 & 0.9744 & 0.9351 & 0.9226 & 0.8202 & 0.9700 \\ 
            L10 & Recall & 0.9723 & 0.9746 & 0.8545 & 0.9412 & 0.9413 & 0.9684 & 0.8896 & 0.7808 & 0.8796 \\
            ~ & F1 score & 0.9815 & 0.9610 & 0.8718 & 0.9655 & 0.9575 & 0.9515 & 0.9058 & 0.8000 & 0.9226 \\ \hline
            ~ & Precison & 0.9791 & 0.9703 & 0.8653 & 0.9869 & 0.9528 & 0.9692 & 0.9310 & 0.7362 & 0.9689 \\ 
            L11 & Recall & 0.9842 & 0.9508 & 0.9180 & 0.9414 & 0.9594 & 0.9508 & 0.8806 & 0.8080 & 0.8803 \\ 
            ~ & F1 score & 0.9816 & 0.9604 & 0.8909 & 0.9636 & 0.9561 & 0.9599 & 0.9051 & 0.7704 & 0.9225 \\ \hline
            ~ & Precison & 0.9846 & 0.9591 & 0.9489 & 0.9817 & 0.9628 & 0.9631 & 0.9283 & 0.7606 & 0.9703 \\ 
            L12 & Recall & 0.9804 & 0.9612 & 0.8360 & 0.9511 & 0.9564 & 0.9590 & 0.8798 & 0.8288 & 0.8817 \\ 
            ~ & F1 score & 0.9825 & 0.9601 & 0.8889 & 0.9662 & 0.9596 & 0.9611 & 0.9034 & 0.7933 & 0.9239 \\ \hline
        \end{tabular}
    \label{evaluation_results1}
\end{sidewaystable}

\subsubsection{Experiments and Observations}

We first applied BiGI separately to the two bipartite knowledge graphs to obtain two sets of embeddings. We then used BioBERT~\cite{lee2020biobert} as the pretrained model. In successive experiments, we aligned the contextual token embeddings at each BERT layer with the corresponding knowledge graph entity embeddings. We trained BioBERT using the annotation and alignment losses together and omitted the alignment loss at test time.

\begin{figure}[th]
  \centering
  \includegraphics[width=2.5in]{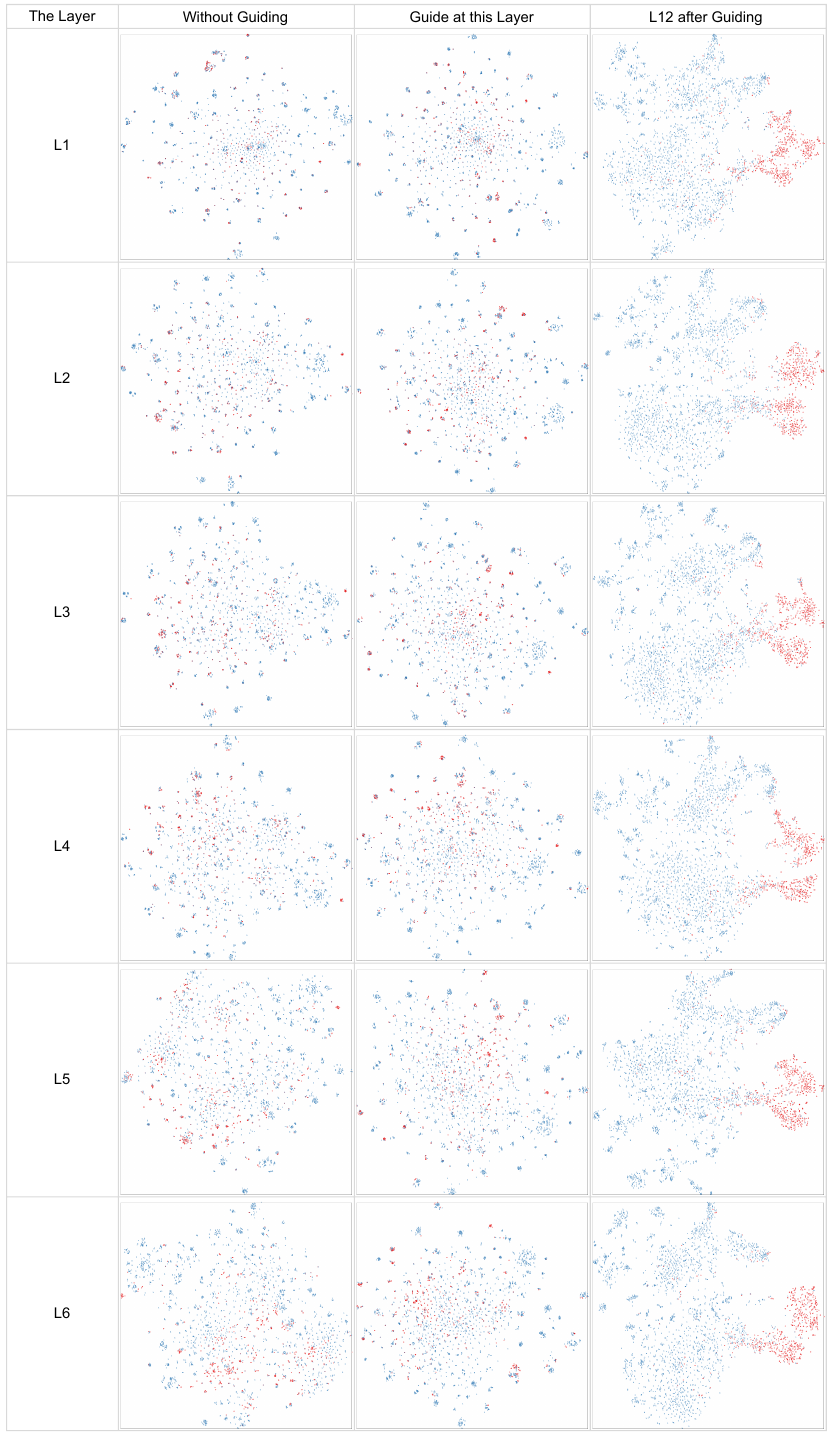}
  \includegraphics[width=2.5in]{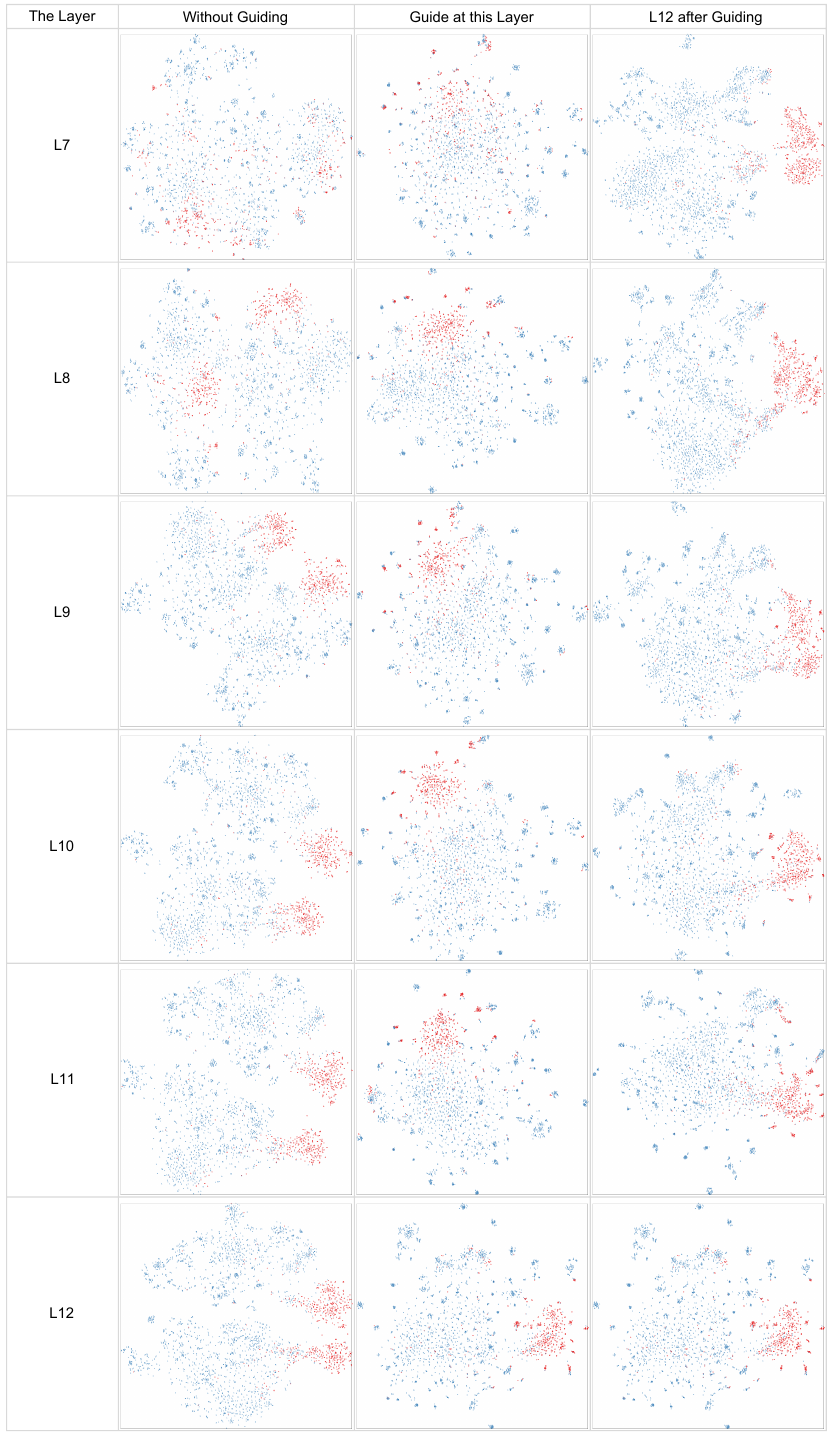}
\caption{Embedding subspaces for ADE (red) and Reason (blue)}
  \label{space1}
\end{figure}

\newpage
We initially split the embedding from a single BERT layer in half and mapped each half to a different knowledge embedding space. The results were not promising. We therefore used two multilayer perceptrons (MLPs), each with two layers. Each MLP mapped the full BERT embedding into one of the two knowledge embedding spaces. Table~\ref{evaluation_results1} presents the results. For both ADE and Reason, guidance at layer 6, a central layer, yielded higher F1 scores than either training without guidance or applying guidance at any other layer. Alignment at layers 5--8 yielded better ADE and Reason scores than alignment at layer 12. One possible explanation is that aligning the final BERT layer with knowledge embeddings may disrupt the local contextual information the model has learned. Aligning an intermediate layer appears more promising because subsequent layers can continue to learn features from the local context.
%

To examine the shared vector subspace learned by the model, we visualize the embeddings in Figure~\ref{space1}. Without knowledge guidance, neither ADE nor Reason embeddings form well-defined clusters in the final layer. Clustering is also weak before layer 9, where the ADE and Reason embeddings remain intermingled. With knowledge guidance, the two clusters become visible as early as the layer at which we apply guidance. This pattern is particularly evident with guidance at layer 6. In the final layer, two clusters are visible regardless of which BERT layer received knowledge guidance.

\subsection{Limitations}

We use the MLP mappings during training only. A nonlinear mapping may therefore learn latent features that are unavailable at test time, limiting its effectiveness. In addition, we map a single BERT embedding space into two distinct knowledge graph embedding spaces, even though each token has only one contextual embedding in a given input sequence.

\section{LLM Knowledge-Distilled ADE Extraction}

Building on our first approach, we develop a second method that uses a Generative Pre-trained Transformer (GPT), a promising large language model (LLM), as a teacher for data augmentation. By creating additional training examples and incorporating them into the training set, we aim to improve the model's ability to identify and extract ADEs from clinical notes while reducing its memory requirements.

\begin{figure*}[htb]
  \centering
  \includegraphics[width=\linewidth]{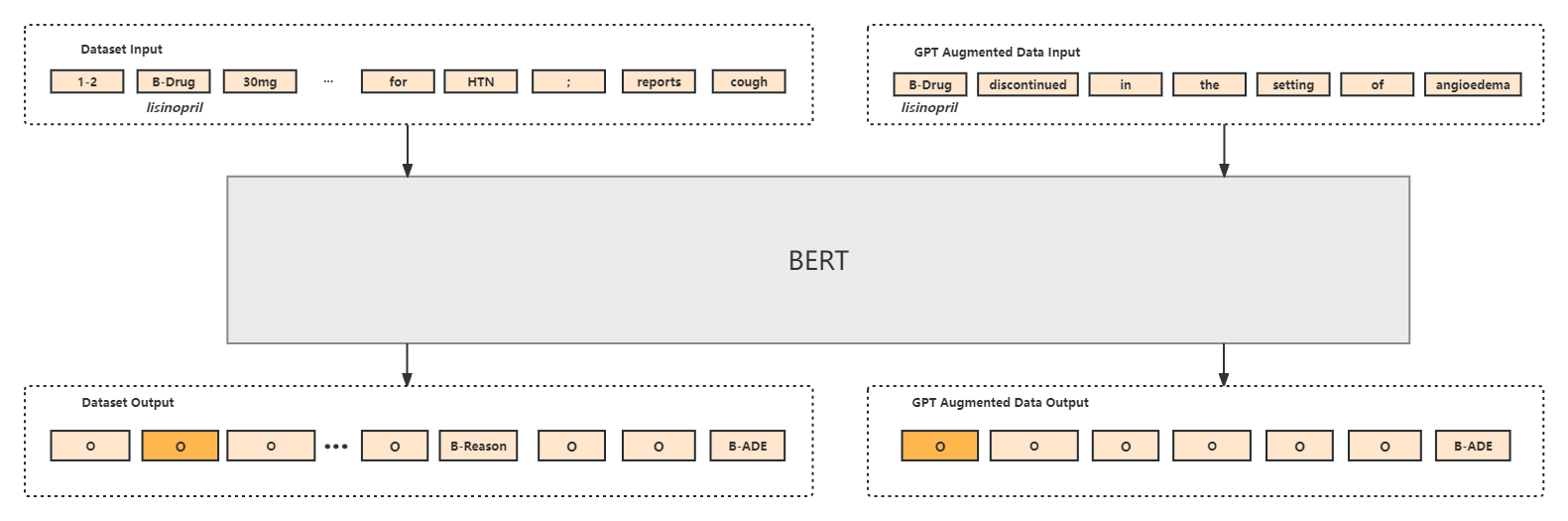}
\caption{Architecture of the ADE extraction model trained through LLM distillation}
  \label{arch2}
\end{figure*}

\subsection{Methodology}

Our second approach uses a BERT architecture similar to that described in Section~3.1.2. The teacher model, GPT-4, produces the additional training data. Figure~\ref{arch2} illustrates the architecture. We also investigate the use of fewer BERT layers to improve memory efficiency.

\subsubsection{Labeling Scheme}

We use a labeling scheme similar to that described in Section~3.1.1, with a particular focus on \textbf{distinguishing ADE entities from Reason entities}. We replace drug names in the input with drug labels so that the model \textbf{uses the rich contextual information in the sentence} instead of relying on the drug names.

\subsubsection{GPT Augmentation Strategies}

We use two distinct GPT-based strategies to augment the training data.

\textit{GPT-Generated Sentences.} We provide GPT-4\footnote{We use gpt-4-1106-preview.} with examples of sentences containing ADEs and ask it to generate new sentences based on those examples. We then use GPT-4 as the teacher to annotate the generated sentences and add them to the training set. Appendix~A provides the prompts.

\textit{GPT-Extracted Sentences.} We use GPT-4 as the teacher to extract ADE-related sentences from clinical notes drawn from the same source and annotate them in a single step. We add the annotated sentences to the training set. Appendix~A also provides the prompt for this strategy.

\subsection{Experiments}

We use the same 2018 n2c2 dataset described in Section~2.1, with 303 discharge summaries for training and 202 for testing. To compare the methods at different training set sizes, we sample either one third or two thirds of the original training set. As in the first approach, we evaluate precision, recall and F1, focusing on \textbf{ADE extraction performance}.

We used GPT to generate 300 new ADE sentences from the examples we supplied. For the subset comprising one third of the original training set, we evaluated three additions separately. We added 150 GPT-generated ADE sentences, 300 GPT-generated ADE sentences or 265 ADE sentences extracted from the remaining two thirds of the training set. We repeated the comparison with a subset comprising two thirds of the original training set. In this case, we added 150 GPT-generated ADE sentences, 300 GPT-generated ADE sentences or 137 ADE sentences extracted from the remaining third.

\subsubsection{Evaluation of Data Augmentation Methods}

We first evaluated the original BERT model, as shown in Table~\ref{table:data_augmentation_performance}. Augmenting the training data with GPT-generated sentences did not consistently improve performance across all metrics. For example, when we used one third of the original training set, adding 150 GPT-generated sentences produced a slight improvement. Adding 300 generated sentences did not yield a similar gain.

Augmentation with GPT-extracted sentences consistently improved performance. When we trained the model on one third of the original training set, adding ADE sentences extracted from the remaining two thirds increased the ADE F1 score. Similarly, when we trained the model on two thirds of the original training set, adding ADE sentences extracted from the remaining third produced a notable improvement in ADE F1.

\begin{sidewaystable}[p]
    \centering
    \begin{minipage}[t]{\linewidth}
        \centering
\caption{Extraction performance across data augmentation strategies}
        \begin{tabular}{|l||r|r|r||r|r|r|}
            \hline
            Entity Type & \multicolumn{3}{c||}{ADE} & \multicolumn{3}{c|}{Reason} \\ \hline
            Performance Metrics & Precision & Recall & F1 Score & Precision & Recall & F1 Score \\ \hline \hline
            Model Trained by Original Training Dataset & 0.8216 & 0.7749 & 0.7976 & 0.9289 & 0.9003 & 0.9144 \\ \hline \hline
            Model Trained by 1/3 Original Training Dataset & 0.7851 & 0.7285 & 0.7557 & 0.9172 & 0.8803 & 0.8984 \\ \hline
            -- by 1/3 Original + 150 GPT-generated ADE sentences & \textbf{0.7873} & \textbf{0.7376} & \textbf{0.7616} & 0.9210 & 0.8707 & 0.8951 \\
            -- by 1/3 Original + 300 GPT-generated ADE sentences & 0.8058 & 0.7015 & 0.7501 & 0.9297 & 0.8584 & 0.8926 \\
            -- by 1/3 + GPT-extracted ADE sentences from the other 2/3 & 0.7260 & 0.7973 & 0.7600 & 0.9219 & 0.8699 & 0.8951 \\ \hline \hline
            Model Trained by 2/3 Original Training Dataset & 0.7200 & 0.8347 & 0.7731 & 0.9294 & 0.8783 & 0.9031 \\ \hline
            -- by 2/3 Original + 150 GPT-generated ADE sentences & 0.8120 & 0.7179 & 0.7621 & 0.8988 & 0.8943 & 0.8965 \\
            -- by 2/3 Original + 300 GPT-generated ADE sentences & 0.7613 & 0.8176 & 0.7884 & 0.9291 & 0.8863 & 0.9072 \\
            -- by 2/3 + GPT-extracted ADE sentences from the other 1/3 & \textbf{0.7912} & \textbf{0.8027} & \textbf{0.7969} & 0.9108 & 0.8939 & 0.9023 \\
            \hline
        \end{tabular}
        \label{table:data_augmentation_performance}
    \end{minipage}
    \par\medskip
    \begin{minipage}[t]{\linewidth}
        \centering
\caption{Comparison of BERT models with different numbers of layers}
        \begin{tabular}{|l||r|r||r|r||r|r|}
            \hline
            Number of BERT Layers & \multicolumn{2}{c||}{12} & \multicolumn{2}{c||}{10} & \multicolumn{2}{c|}{8} \\ \hline
            Entity Type & ADE & Reason & ADE & Reason & ADE & Reason \\ \hline \hline
            Model Trained by Original Training Dataset & 0.7976 & 0.9144 & 0.7818 & 0.9091 & 0.7704 & 0.9066 \\ \hline \hline
            Model Trained by 1/3 Original Training Dataset & 0.7557 & 0.8984 & 0.7380 & 0.8926 & 0.7235 & 0.8938 \\ \hline
            -- by 1/3 Original + 150 GPT-generated ADE sentences & \textbf{0.7616} & 0.8951 & 0.7415 & 0.8939 & 0.7229 & 0.8901 \\
            -- by 1/3 Original + 300 GPT-generated ADE sentences & 0.7501 & 0.8926 & 0.7370 & 0.8919 & 0.7197 & 0.8868 \\
            -- by 1/3 + GPT-extracted ADE sentences from the other 2/3 & 0.7600 & 0.8951 & \textbf{0.7532} & 0.8926 & \textbf{0.7304} & 0.8909 \\ \hline \hline
            Model Trained by 2/3 Original Training Dataset & 0.7731 & 0.9031 & 0.7715 & 0.9011 & 0.7516 & 0.9029 \\ \hline
            -- by 2/3 Original + 150 GPT-generated ADE sentences & 0.7621 & 0.8952 & 0.7754 & 0.9018 & 0.7468 & 0.8992 \\
            -- by 2/3 Original + 300 GPT-generated ADE sentences & 0.7884 & 0.9072 & 0.7765 & 0.8995 & 0.7715 & 0.9014 \\
            -- by 2/3 + GPT-extracted ADE sentences from the other 1/3 & \textbf{0.7969} & 0.9023 & \textbf{0.7851} & 0.9026 & \textbf{0.7768} & 0.8994 \\
            \hline
        \end{tabular}
        \label{table:bert_layer_performance}
    \end{minipage}
    \label{table:combined_performance}
\end{sidewaystable}

\clearpage
\subsubsection{Assessment of Model Memory Efficiency}

To demonstrate the memory efficiency of our model, we conducted experiments with fewer BERT layers. We first reduced the number of layers to 10, or 5/6 of the original encoder depth, and then to 8, or 2/3 of the original depth. Table~\ref{table:bert_layer_performance} presents the results.

With one third of the original training data, the 10-layer BERT model (five sixths of the original depth) trained with GPT-extracted sentences performed comparably to the full 12-layer model trained without data augmentation. With two thirds of the original training data, the 8-layer BERT model (two thirds of the original depth) trained with GPT-extracted sentences even outperformed the full 12-layer model trained without augmentation.

\subsection{Observations and Discussion}

Our evaluation suggests that GPT-generated data may differ qualitatively from the original training data. Augmenting the training set with generated data may therefore yield a slight improvement or leave performance unchanged. Augmentation with GPT-extracted data from homogeneous sources appears to be more effective.

The memory efficiency experiments further demonstrate the effectiveness of this approach. Our model maintains its extraction performance while using memory more efficiently. Its memory requirements are substantially lower than those of GPT-based models.

The limited gains in performance, particularly with GPT-generated data, may be attributable to LLM hallucinations~\cite{rawte2023survey}. Hallucinations occur when an LLM generates information that is inaccurate or irrelevant to the context. This problem is particularly relevant to specialized tasks such as ADE extraction.

Advances in extended reasoning with OpenAI's o1 and o3 models have significantly improved the ability of language models to identify causal relationships~\cite{zhong2024evaluation}. By reasoning through complex problems step by step, these models can establish causal relationships more accurately. In future work, we plan to explore o1, o3, GPT-5, and GPT-6 as candidate teacher models to reduce hallucinations and further improve the accuracy of ADE extraction.

\section{Conclusion}\label{sec7}

In this paper, we present two innovative approaches that enhance the ability of transformer-based models to extract ADEs. The first integrates external medical knowledge into BERT representations through embedding space mapping, improving extraction accuracy. The second uses large language models for data augmentation. We show that GPT-extracted data from homogeneous sources can effectively improve model performance. Our finding that BERT can maintain its performance with fewer layers highlights the potential for greater memory efficiency. Future work will focus on further optimizing both approaches and exploring their applicability to other clinical NLP tasks.

\backmatter

\section*{Declarations}

\textbf{Funding:} This research was supported by Hong Kong Baptist University. \\
\textbf{Conflict of interest:} The authors declare that they have no conflict of interest. \\
\textbf{Ethics approval:} Not applicable. \\
\textbf{Consent to participate:} Not applicable. \\
\textbf{Consent for publication:} Not applicable. \\

\begin{appendices}
\section{LLM Distillation Prompts}\label{secA1}

The following prompt templates were used to generate and annotate ADE sentences during LLM distillation.

\begin{mdframed}\scriptsize
\subsubsection*{Prompt for Generating ADE Sentences}

The following is a set of sentences. Each sentence contains one or more drugs and their associated adverse drug events (ADE). Some sentences also include the reasons for taking the drugs. Please categorize these sentences into different types based on their content, then create a new set of similar sentences:

\ldots

\end{mdframed}

\begin{mdframed}\scriptsize
\subsubsection*{Prompt for Annotating GPT-Generated Sentences}

You are a medical NLP expert. Please carefully examine the provided sentences, each mentioning one or more named drugs. For each sentence, determine if it includes information about adverse drug events (ADEs), reasons for the drugs, or both. Extract these sentences and structure the findings in JSON format with the following details:

'Sentence': The original sentence from the article.

'Drug': The specific name of the drug mentioned in the sentence.

'ADE': A list of adverse drug events mentioned in the sentence, if any. If multiple ADEs are mentioned, list each one separately. Each ADE should be described with 'text' indicating the name of the ADE, and 'start' indicating the starting position of the ADE in the sentence.

'Reason': A list of the reasons or indications for using the drug, if mentioned. If multiple reasons are mentioned, list each one separately. Each reason should be described with 'text' and 'start' (the starting position of the reason in the sentence).

Ensure that each extracted sentence contains at least one ADE. Exclude sentences that do not specify a drug name or lack the ADE. If a sentence mentions multiple entities, separate each into individual entities for clarity and detailed analysis.

The sentences:

\ldots

\end{mdframed}

\clearpage
The following prompt template was used to extract and annotate ADE sentences from clinical notes during LLM distillation.

\begin{mdframed}\scriptsize
\subsubsection*{Prompt for Annotating GPT-Extracted Sentences}

You are a medical NLP expert. Please carefully examine the provided clinical notes to identify sentences that specifically mention one or more named drug. For each identified sentence, determine if it includes information about adverse drug events (ADEs), reasons for the drugs, or both. Extract these sentences and structure the findings in JSON format with the following details:

'Sentence': The original sentence from the article.

'Drug': The specific name of the drug mentioned in the sentence.

'ADE': A list of adverse drug events mentioned in the sentence, if any. If multiple ADEs are mentioned, list each one separately. Each ADE should be described with 'text' indicating the name of the ADE, and 'start' indicating the starting position of the ADE in the sentence.

'Reason': A list of the reasons or indications for using the drug, if mentioned. If multiple reasons are mentioned, list each one separately. Each reason should be described with 'text' and 'start' (the starting position of the reason in the sentence).

Template:

    \{
    
        "Sentence": "Gabapentin used for neuropathic pain in a diabetic patient, careful monitoring for dizziness",
        
        "Drug": "Gabapentin",
        
        "ADE": [{"text": "dizziness", "start": 69}],
        
        "Reason": [{"text": "neuropathic pain", "start": 17}]
        
    \}

Sentences must explicitly mention a drug name. Ensure that each extracted sentence contains at least one ADE. Exclude sentences that do not specify a drug name or lack the ADE. If a sentence mentions multiple entities, separate each into individual entities for clarity and detailed analysis.

Clinical notes:

\ldots

\end{mdframed}

\end{appendices}

\setlength{\bibsep}{7pt}
\bibliography{sn-bibliography}

\end{document}